# Semantic Relatedness measurement from Wikipedia & WordNet using modified Normalized Google Distance

Saket Karve, Vasisht Shende and Swaroop Hople

Veermata Jijabai Technological Institute, Mumbai, India
{saketk1.sk, vasishtshende77, hopleswaroop}@gmail.com

**Abstract.** Many applications in natural language processing require semantic relatedness between words to be quantified. Existing WordNet based approaches fail in case of non-dictionary words, jargons or some proper nouns. Meaning of terms evolve over years which have not been reflected in WordNet. However, WordNet cannot be ignored as it considers the semantics of the language along with its contextual meaning. Hence, we propose a method which uses data from Wikipedia and WordNet’s Brown corpus to calculate semantic relatedness using modified form of Normalized Google Distance (NGD). NGD incorporates word sense derived from WordNet and occurrence over the data from Wikipedia. Through experiments we performed on a set of selected word pairs, we found that the proposed method calculates relatedness that significantly correlates human intuition.

## 1 Introduction

Natural Language Processing (NLP) is the ability of computer program to understand human (natural) language as it is spoken. NLP has found wide range of applications to redefine the ways human and computers interact. Challenges in NLP applications are owing to the fact that human language is not precise as opposed to highly structured and definite machine-readable languages. Human language contains slangs, multiple dialects and it depends on the context and many such complex variables. Complex NLP applications largely consider the meaning of words from their context and usage along with other words based on the English literature available as dataset. This makes some of the application like text summarization [2-3], keyword extraction [4-5] difficult to analyze as the output varies with human understanding.

Over the years more words are being added to the literature. NLP uses semantic relatedness [6-8] as a metric to understand the word sense. Semantic relatedness is a technique to measure the semantic distance between a pair of words according to the context, ontology and their occurrences in a corpus. Semantic relatedness quantifies human intuition and calculates the ideological closeness in the meaning of the words and their combined usage in the literature. The relatedness of a pair of words which are unrelated in meaning and are rarely used together should be minimum. For example, {Launch, Towel}. A set of words which finds close relation as per human intuition should have high relatedness value. For example, {Bird, Fly}. A machine could “read” a human language better when it can understand slangs and vernaculars which are extensively used but are not available in traditional dictionaries. For example, perceptron, SpaceX, etc. An updated corpus provides diverse context to calculate relatedness in the words, for example, {Apple, Computer}.

In this paper we propose a modified form of Normalized Google Distance [1] which can be used to quantify the relatedness between two words irrespective of their source. The paper is organized as follows. With a brief introduction here in Sec-tion 1, Section 2 covers the details of the existing knowledge-based approaches used to calculate semantic similarity. The proposed method is detailed in Section 3. The results obtained have been presented in Section 4 along with a detailed analysis of the observations. Finally, conclusions are drawn in Section 5.

## 2 Existing similarity measures

There have been many text similarity and/or relatedness measures used in various applications of Natural Language Processing. Earlier methods incorporated a simple lexical analysis of words and a score determined based on the number of matching lexical units [9]. These basic methods were improved by considering more sophisticated lexical properties like word stemming, part-of-speech tagging, removing stop words, etc. However, it is found that these lexical similarity measures fail to consider the contextual meaning and semantics of the words in determining the similarity score. Later, semantic networks like WordNet [10] were developed which presents a huge knowledge base of words in the form of a hierarchy. Words are inter-connected on the basis of six types of relations as defined in WordNet. Semantic relatedness scores are calculated based on the path connecting the two words of concern in this knowledge base. Various methods to calculate relatedness using WordNet (or similar) corpus have been proposed. Path similarity, Leacock & Chodorow (lch) [11] and Wu & Palmer (wup) [12] quantify the relatedness between two words based on the length of the path and/or the depth of the nodes in the hierarchy. Resnik (res) [13], Lin [14] and Jiang & Conrath (jcn) [15] produce relatedness scores based on the information content of the words and its least common subsumer (LCS) with reference to a standard corpus available in WordNet. These knowledge-based methods consider the relations among various concepts in the literature when calculating the relatedness scores. However, they fail to take into account the changing meanings of words over the years. Jargons and proper nouns like name of an organization, names of great personalities, etc. are not updated in such knowledge base. Corpus based methods like Pointwise Mutual Information (PMI) [16], Latent Semantic Analysis (LSA) [17] and Normalized Google Distance (NGD) [1] take into account the probability of occurrence of words over a large data store like Google, Wikipedia and similar. This helps capture more information about words exclusively from a large corpus based on the usage of the words.

**Pointwise Mutual Information:** PMI [16] is an unsupervised relatedness measure. The relatedness score is calculated based on the mutual co-occurrence of words over a large corpus. PMI similarity for two words $w_1$ and $w_2$ is calculated using the following formula,

$$PMI(w_1, w_2) = \log_2 \left( \frac{p(w_1 \, AND \, w_2)}{p(w_1) \times p(w_2)} \right) \tag{1}$$

Where,

$$\begin{aligned} p(w_1 \, AND \, w_2) &= PNEAR(w_1 \, AND \, w_2) \\ &= \frac{hits(w_1 \, NEAR \, w_2)}{WebSize} \end{aligned}$$

The probabilities are calculated based on the total hits of the given words as obtained from the corpora. The numerator represents the probability of the two words occurring together and the denominator is the product of their independent probabilities of occurrence.

**Normalized Google Distance:** NGD [1] also uses the number of hits of a word from a large corpus but calculates the semantic distance between the two words. The relatedness score can be estimated from the distance as its reciprocal. NGD between two words $x$ and $y$ is calculated as,

$$NGD(x, y) = \frac{max\{\log(f(x)), \log(f(y))\} - \log(f(x, y))}{\log M - min\{\log(f(x)), \log(f(y))\}} \tag{2}$$

Where, M is the total number of webpages searched (generally a constant), $f(x)$ is the number of hits of the word $x$ in the corpora and $f(x, y)$ is the number of times the two words occurred together in one webpage. The above formula gives a normalized score which ranges from 0 to $\infty$. A distance of zero indicates the two words are identical and a distance of $\infty$ indicates absolutely no relation between the two words.

NGD has been found to be better than PMI on most of the datasets. PMI tends to be more biased towards word pairs which co-occur more often than independently. NGD tends to produce an unbiased outcome.

The number of hits can be calculated from various API’s like Google Custom Search API [18], Wikipedia API [19], Yahoo API [20].

**Google API (Google Custom Search API).** We use Application Program Interface (API) provided by various search engines to calculate hits of a particular word which means the total number of times the particular word appears in the search engine. Google provides an API through which we can calculate the total hits of a particular word. Google Search API enables us to collect data from various websites, blogs, etc.

However, this API is highly unreliable. The number of hits of a given word changes every time the API is called. This results in a different outcome on every execution.

**Yahoo API (Yahoo Partner ads).** This API is also referred as BOSS search API. This API uses the Yahoo search engine to calculates the number of hits of a given word. But this API was discontinued from 31st March 2016 and an alternative Yahoo Partner ad was. However, the Yahoo search API is for business analysis purpose and its integration is paid.

**Wikipedia Search API (MediaWiki Search API).** Wikipedia provides a REST API which allows accessing all the Wikipedia articles. It is highly reliable because the context of the word always remains the same. Hence, the total count of the word remains same unless a new article is added containing the word of our concern. Moreover, it is available for free and provides easy access to resources. Therefore, we have used Wikipedia’s API.

The modified form of NGD derives similarity metric based on the Information Content(IC) of the words obtained from WordNet’s Brown Corpus [21] and the probability of the words from Wikipedia. IC considers natural language sense of the words and Wikipedia provides the occurrence statistics of the words. Integration of these two factors gives the semantic distance between the words that incorporates traditional usage and definition from WordNet along with the newly formed word sense provided by Wikipedia.

# 3 Modified Normalized Google Distance

Knowledge base like WordNet has corpora like the brown corpus which manifest semantic information. This information cannot be ignored while quantifying the relatedness between words. Corpus based methods like NGD consider only the way the words have been used over a large corpus and tend to ignore the semantics of the language. In order to make sure the semantics of words are preserved while quantifying relatedness, we propose a modified form of the Normalized Google Distance. The information content of the words present in the WordNet corpus is considered instead of the probabilities calculated based on the number of hits from a more general source like the internet. Data from the internet can be skewed at times and can lead to an incorrect estimation of the relatedness score. Including information from WordNet tries to balance the negative impact of this skewness and gives a more unbiased estimate.

The original formulation of NGD is based on the natural logarithm of the number of hits of a given word. However, the information content as provided by WordNet is the natural logarithm of the probability of occurrence of the given word. Hence, in order to incorporate this data, we modify the formulation to consider the logarithm of probabilities instead of absolute hits of the given word.

Equations 6, 8, 10 represents the modified form of NGD. This novel form integrates information from two sources and calculates the distance between words. Relatedness of a word pair is the reciprocal of its distance. Information Content (IC) retains word sense of word pair from WordNet’s hierarchy and the context of words from Brown

Corpus. Brown Corpus is a set of text documents containing news articles. Hence, it has words with common usage and current literary use.

A word can be dictionary defined or a slang, jargon, vernacular, etc. The latter is not defined in WordNet. Therefore, calculating relatedness of such words is not possible. Modified NGD is formed considering such words and is implemented for three cases,

**Both words in WordNet.** IC of both words is independently obtained from WordNet. Since WordNet does not provide IC for a word pair i.e. for words occurring together in the corpus, it is estimated from the common hits obtained from Wikipedia. The estimated IC, hits as obtained from Wikipedia, IC of individual words as obtained from WordNet and hits of individual words as obtained from Wikipedia is assumed to be proportional to each other. The proportionality constant used for the estimation is the average of the ratio of hits from Wikipedia to hits obtained from WordNet for the two words as shown in equations (3) and (4).

$$\alpha_x = \frac{p(x)}{e^{-ic_x}} \quad ; \quad \alpha_y = \frac{p(y)}{e^{-ic_y}} \tag{3}$$

$$\alpha_{avg} = \frac{\alpha_x + \alpha_y}{2} \tag{4}$$

This estimated proportionality constant is used to get an estimate for the IC of both the words together as shown in equation (5).

$$ic_{xy} = \log\left(\frac{p(x\ AND\ y)}{\alpha_{avg}}\right) \tag{5}$$

Equation 6 gives the NGD for such word pair,

$$NGD_{WN}(x, y) = \frac{max\{(-ic_x), (-ic_y)\} - (ic_{xy})}{-\,min\{(-ic_x), (-ic_y)\}} \tag{6}$$

**Both words in Wikipedia.** When both words are not present in the WordNet corpus IC cannot be used to calculate NGD of the words. Therefore, IC is replaced by its counterpart hit probability. Wikipedia provides hits of a word and hits of word pair. Hit Probability is calculated as the ratio of hits to articles searched. Wikipedia had 5554235 articles in the English language [22] at the time of conducting this research. Total documents searched being a constant hit probability is given as,

$$p(x) = \frac{hit(x)}{5553245} \tag{7}$$

Where,

$x$ = word(s) to be searched

$hit(x)$ = hits of word $x$ as per Wikipedia

$p(x)$ = Hit Probability of word $x$

Modified form of NGD for this case of word pair is given as,

$$NGD_{Wiki}(x,y) = \frac{max\{log(p(x)), log(p(y))\} - \log(p(x\ AND\ y))}{-\,min\{log((p(x)), log(p(y))\}} \tag{8}$$

**Only one word in wordnet.** A word pair where only one word has its meaning defined in WordNet requires the relatedness calculation to be based on two different corpora. For the word which is available in WordNet, IC is retrieved from WordNet’s Brown corpus. For the other word, hit probability is calculated from the data obtained from Wikipedia. Relatedness calculation of such words is done by estimating a comparable parameter that is available for both words. IC is calculated as the negative logarithm of word probability i.e. negative likelihood from the documents in the Brown Corpus. Therefore, the counterpart of hit probability of words from Wikipedia is the concept probability viz. IC from Brown Corpus is used as a substitute to word probability for such words.

$$IC = -\log(concept\ probability) \tag{9}$$

Modified NGD for such hybrid combination is given as,

$$NGD_{hybrid}(x,y) = \frac{max\{log(p(x)), -ic_y\} - log(p(x\ AND\ y))}{-min\{log(p(x)), -ic_y\}} \tag{10}$$

# 4 Results and Analysis

Experiments were conducted using a few word pairs from the standard Rubeinstien dataset [23] and remaining have been picked such that a proper comparison of the performance can be made. All words from this dataset can be found in WordNet. Hence, in order to test the validity of other cases, we have considered word pairs which are best suitable for this task. We test the performance of the algorithm against human intuition for the relatedness among the two words and similar existing algorithms for the respective cases.

When both words are available in WordNet, we compare the results with Resnik (res), Jiang & Conrath (jcn) and Wu & Palmer (wup) similarity measures along with human intuition. The output of the proposed algorithm represents the distance between the two words and not the relatedness between them directly. Words which are closer to each other have less distance between them and are more related to each other. The relatedness is calculated by taking the reciprocal of the output. Modified NGD model returns relatedness by taking the reciprocal of the NGD distance. All other measures used, directly calculate the relatedness and/or similarity between the two words. Table 1 shows the results obtained for this case.

**Table 1.** Comparison of word relatedness measures – Both words from WordNet.

| Sr. No. | Word 1 | Word 2 | res | jcn | wup | Human Intuition | Modified NGD Model |
|---|---|---|---|---|---|---|---|
| 1 | car | automobile | 7.59 | $e^{300}$ | 1.0 | 0.9 | 4.424779 |
| 2 | gem | jewel | 2.31 | 0.05 | 0.58 | 0.85 | 3.012048 |
| 3 | boy | lad | 5.33 | 0.14 | 0.67 | 0.55 | 2.617801 |
| 4 | coast | shore | 9.42 | 1.39 | 0.91 | 0.8 | 4.132231 |
| 5 | asylum | madhouse | 3.98 | 0.07 | 0.63 | 0.6 | 2.673797 |
| 6 | magician | wizard | 2.33 | 0.06 | 0.63 | 0.7 | 2.777778 |
| 7 | midday | noon | 11.06 | $e^{300}$ | 1.0 | 0.85 | 4.115226 |
| 8 | furnace | stove | 2.31 | 0.06 | 0.45 | 0.55 | 2.617801 |
| 9 | food | fruit | 0.80 | 0.09 | 0.29 | 0.5 | 2.5 |
| 10 | bird | cock | 0.80 | 0.06 | 0.21 | 0.45 | 2.531646 |
| 11 | bird | crane | 2.22 | 0.06 | 0.6 | 0.6 | 2.03252 |
| 12 | tool | implement | 5.87 | 1.52 | 0.93 | 0.55 | 2.597403 |
| 13 | brother | monk | 2.33 | 0.07 | 0.57 | 0.55 | 3.134796 |
| 14 | lad | brother | 2.33 | 0.07 | 0.60 | 0.5 | 2.020202 |
| 15 | crane | implement | 1.53 | 0.06 | 0.47 | 0.25 | 1.3947 |
| 16 | journey | car | 0.0 | 0.07 | 0.09 | 0.6 | 2.610966 |
| 17 | monk | oracle | 2.33 | 0.06 | 0.57 | 0.55 | 2.202643 |
| 18 | cemetery | woodland | 1.29 | 0.05 | 0.43 | 0.5 | 2.415459 |
| 19 | food | rooster | 0.81 | 0.06 | 0.21 | 0.5 | 1.420455 |
| 20 | coast | hill | 5.88 | 0.13 | 0.67 | 0.7 | 4.830918 |
| 21 | shore | graveyard | 1.29 | 0.05 | 0.43 | 0.4 | 2.398082 |
| 22 | monk | slave | 2.33 | 0.07 | 0.67 | 0.45 | 2.881844 |
| 23 | coast | forest | 0.0 | 0.05 | 0.17 | 0.45 | 3.636364 |
| 24 | lad | wizard | 2.33 | 0.07 | 0.67 | 0.4 | 2.09205 |
| 25 | forest | graveyard | 0.0 | 0.05 | 0.13 | 0.4 | 2.457002 |
| 26 | shore | voyage | 0.0 | 0.05 | 0.13 | 0.7 | 3.378378 |
| 27 | bird | woodland | 1.29 | 0.07 | 0.40 | 0.6 | 2.967359 |
| 28 | furnace | implement | 2.31 | 0.08 | 0.59 | 0.2 | 1.529052 |
| 29 | acid | chemistry | 0.60 | 0.05 | 0.21 | 0.9 | 6.666667 |
| 30 | cat | pet | 4.95 | 0.09 | 0.64 | 0.8 | 3.012048 |
| 31 | contract | policy | 0.596 | 0.06 | 0.24 | 0.8 | 3.508772 |
| 32 | course | subject | 0.596 | 0.07 | 0.31 | 0.75 | 3.174603 |
| 33 | wasp | cricket | 2.22 | 0.05 | 0.57 | 0.7 | 3.095975 |
| 34 | cricket | bat | 4.94 | 0.07 | 0.58 | 0.95 | 5.524862 |
| 35 | locust | centipede | 7.78 | $e^{-300}$ | 0.75 | 0.6 | 1.650165 |
| 36 | mercury | fever | 0.60 | 0.04 | 0.25 | 0.7 | 3.636364 |
| 37 | factorial | smile | 0.60 | $e^{-300}$ | 0.24 | 0.25 | 0.896861 |
| 38 | extrema | maximum | 0.0 | 0.05 | 0.15 | 0.7 | 1.43472 |

As seen from the results in Table I, the output of Wu & Palmer (wup) is normalized between a range from 0 to 1. Resnik (res) and Jiang & Conrath (jcn) produces output in the range from 0 to $\infty$. Resnik (res) produces output comparable to the human intuition in their respective ranges. However, in case of a few word pairs, the results deviate a lot from expectations. Jiang & Conrath (jcn) tends to show random behavior than the expectation. Wu & Palmer (wup) does a comparatively better job and is quite close to the human intuition. The output of the proposed NGD model is normalized while generating the graphs for ease in comparison. The proposed NGD model gives results much closer to the human intuition in almost every case as can be seen from the Fig. 1.

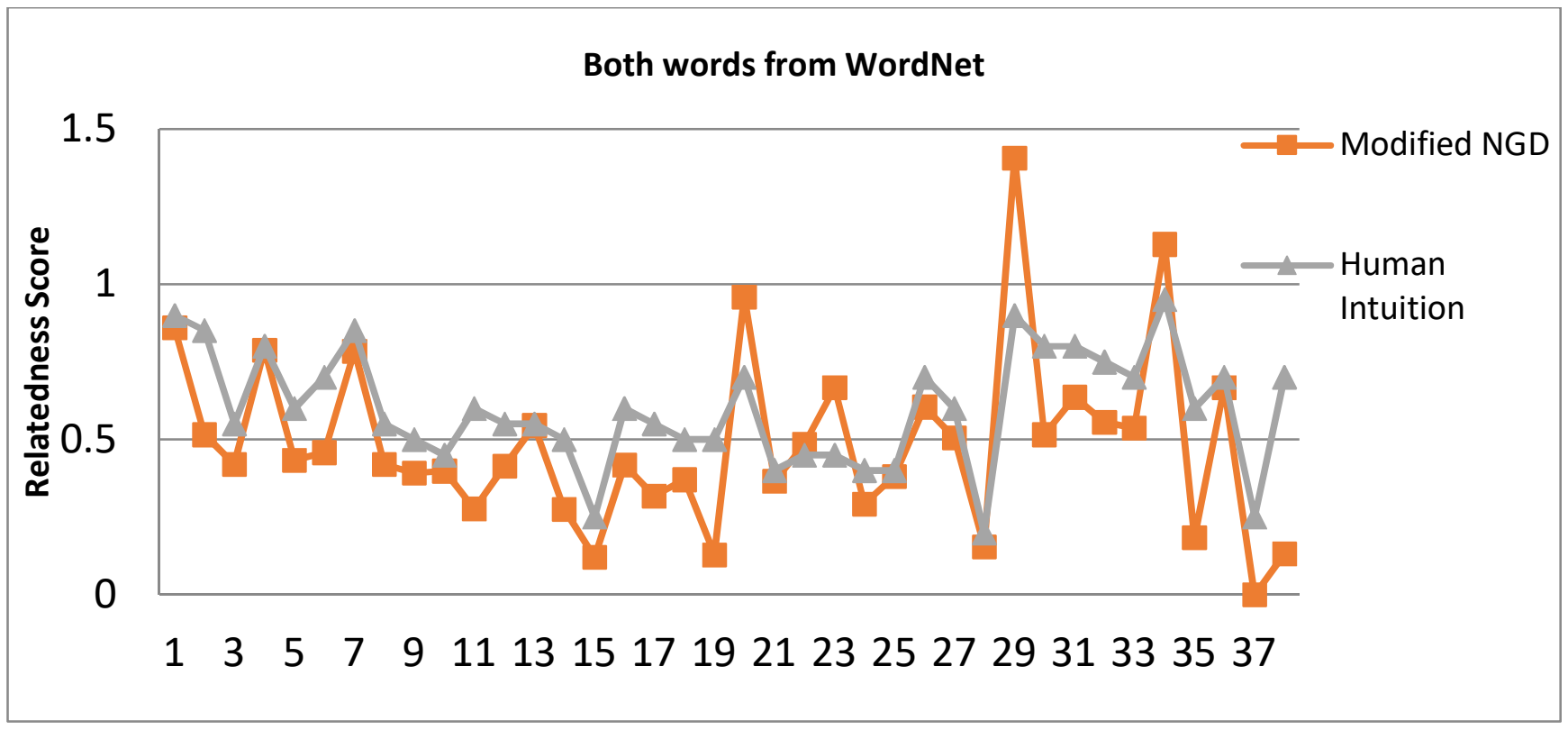

**Fig. 1.** Comparison of Modified NGD and Human Intuition - Both words from WordNet.

When both words are not found in WordNet, we need to calculate the relatedness using data from Wikipedia. In this case, we compare the results of our proposed algorithm with the results obtained from the PMI similarity measure and human intuition. The results obtained can be found in Table 2.

**Table 2.** Comparison of word relatedness measures – Both words from Wikipedia.

| Sr. No. | Word 1 | Word 2 | PMI | Human Intuition | Modified NGD Model |
| --- | --- | --- | --- | --- | --- |
| 1 | perceptron | hyperloop | -15.75 | 0.2 | 1.841621 |
| 2 | renault | mahindra | -16.49 | 0.75 | 2.105263 |
| 3 | baleno | kwid | -14.2 | 0.7 | 2.083333 |
| 4 | cout | printf | -12.52 | 0.9 | 3.344482 |
| 5 | cout | cin | -16.35 | 0.8 | 1.782531 |
| 6 | ariane | perceptron | $\infty$ | 0.15 | 0 |
| 7 | ariane | spaceX | -19.02 | 0.6 | 1.457726 |
| 8 | perl | scanf | -13.57 | 0.55 | 2.03252 |

PMI tends to produce output similar to our proposed modified NGD model. However, it has a wider range on the negative side of the number line. This makes it difficult to interpret and use as a relatedness measure. Fig. 2 shows the comparison of the proposed model with human intuition in a normalized range.

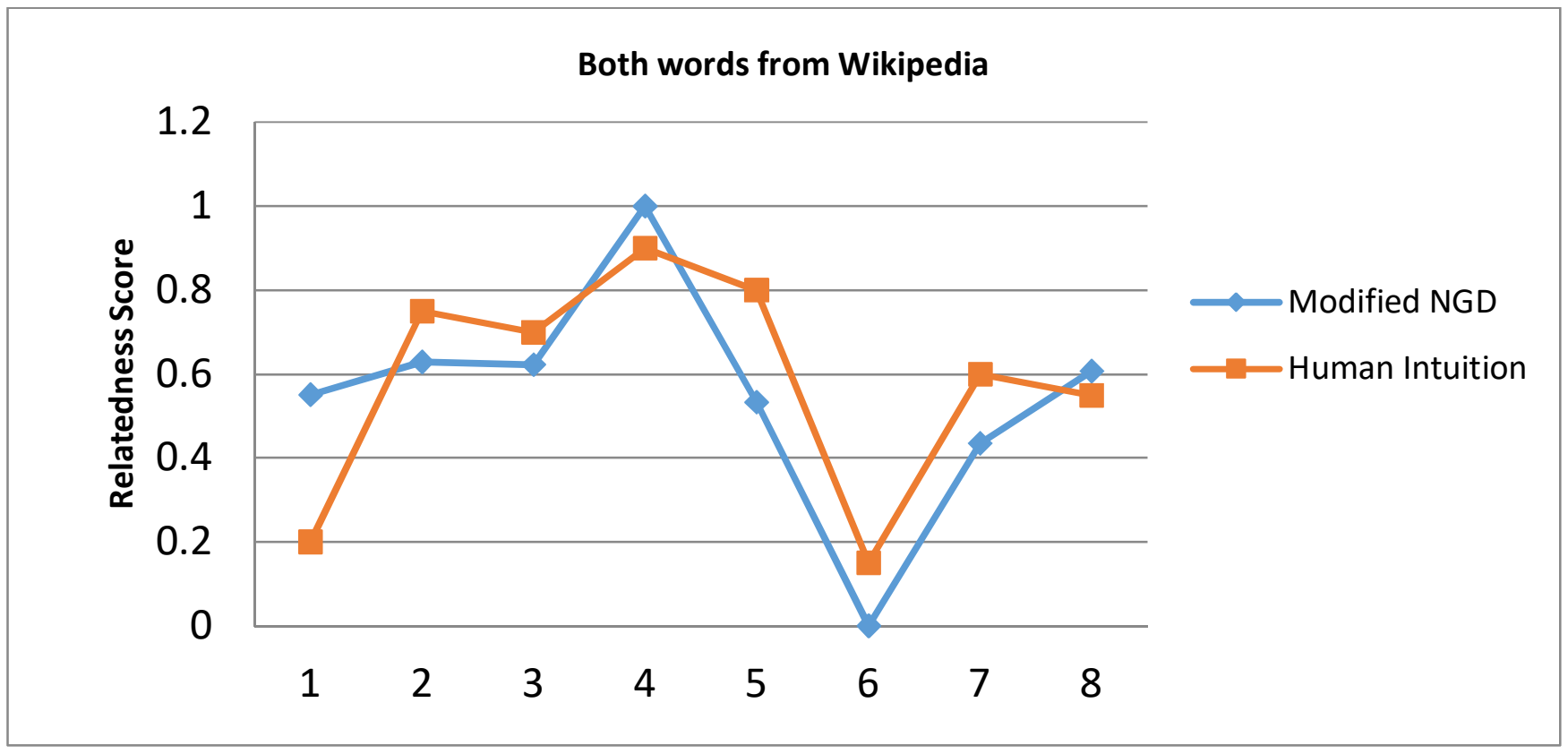

**Fig. 2.** Comparison of Modified NGD and Human Intuition - Both words from Wikipedia.

When just one word is present in WordNet, we compare the result with just human intuition as no other algorithm is found to work with such word pairs. Table 3 shows the results obtained in this case. The results are depicted in a graphical manner in fig. 3.

**Table 3.** Comparison of word relatedness measures – Only one word from WordNet

| Sr. No. | Word 1 | Word 2 | Human Intuition | Modified NGD Model |
|---|---|---|---|---|
| 1 | passenger | hyperloop | 0.75 | 5.91716 |
| 2 | company | mahindra | 0.9 | 10.86957 |
| 3 | car | scanf | 0.15 | 1.519757 |
| 4 | output | printf | 0.75 | 3.436426 |
| 5 | input | cin | 0.75 | 3.484321 |
| 6 | neural | perceptron | 0.55 | 2.544529 |
| 7 | rocket | spacex | 0.75 | 3.921569 |
| 8 | computer | scanf | 0.6 | 2.994012 |
| 9 | rocket | renault | 0.25 | 2.55102 |
| 10 | pearl | baleno | 0.3 | 4.651163 |
| 11 | pearl | perl | 0.25 | 3.389831 |
| 12 | airline | ariane | 0.4 | 3.236246 |
| 13 | standard | cout | 0.5 | 2.03666 |

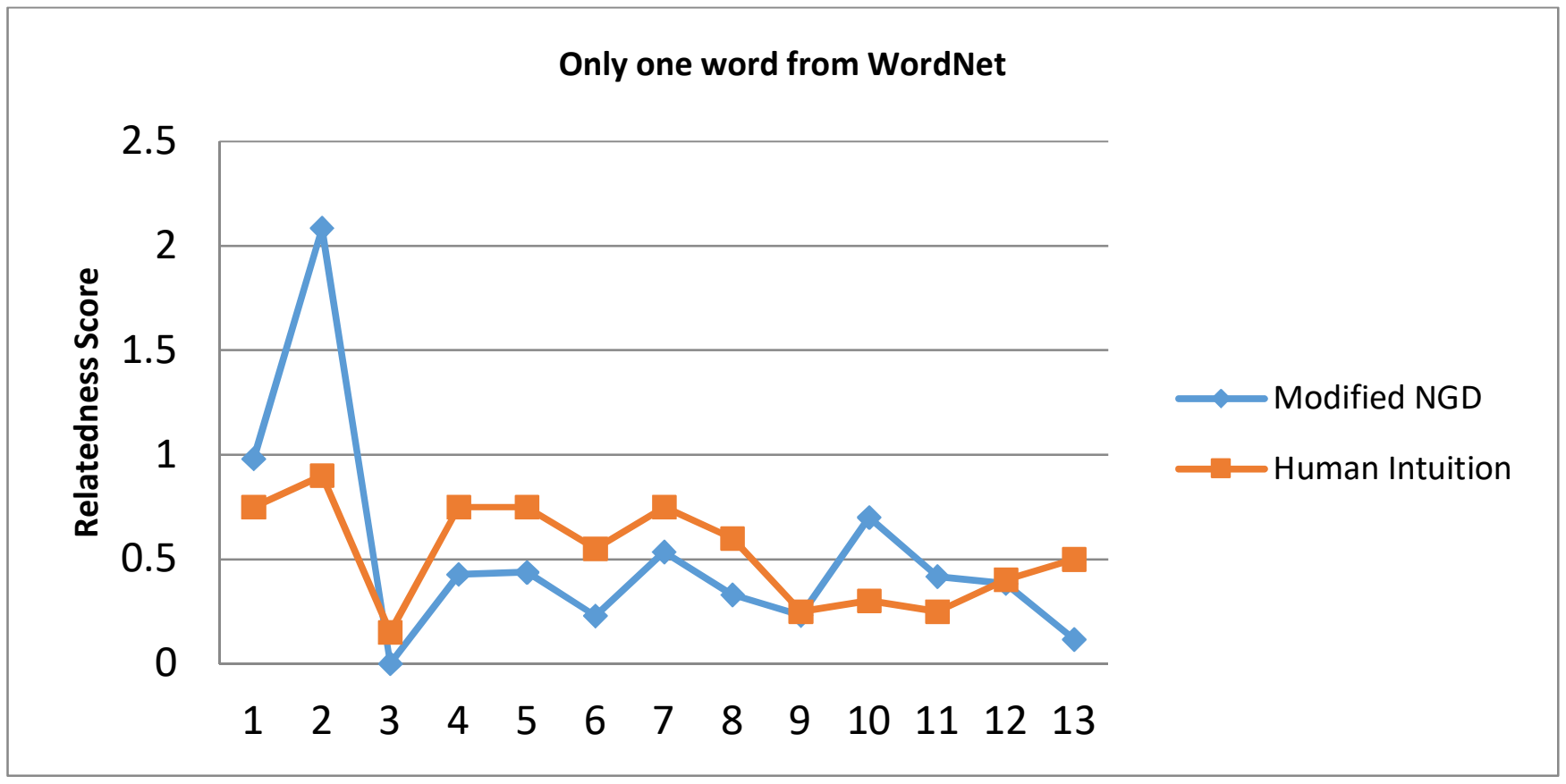

**Fig. 3.** Comparison of Modified NGD and Human Intuition - Only one word from WordNet.

# 5 Conclusion

In this paper, we have developed a novel approach, modified NGD that incorporates non-dictionary terms to calculate relatedness of a set of words considering their word sense and their occurrences in Wikipedia. After testing the modified form of NGD against other semantic relatedness measures, following conclusions are observed.

1. Incorporating Wikipedia helps consider jargons, proper nouns and words with modified definitions which are not reflected in the traditional WordNet Corpus. For example, Apple Inc. Wikipedia reflects the new meaning between two words which is not available in English literature.
2. Modified NGD works at par with human intuition when tested against a set of word pairs which contain one word from the WordNet corpus and the other not present in WordNet.
3. Modified NGD outperforms PMI-IR for quantifying relatedness between two words. Modified NGD gives a normalized measure.
4. However, it has been found that the modified NGD works better when both the words are present in Wikipedia or WordNet. More work needs to be done in the case when both the words are not from the same source.